\documentclass[runningheads,a4paper]{llncs}
\usepackage[english]{babel}
\usepackage{graphicx}
\usepackage{booktabs}
\usepackage{url}
\usepackage{longtable}
\usepackage{array}
\usepackage{listings}
\usepackage{placeins}
\usepackage{tikz}
\usetikzlibrary{arrows.meta,positioning}
\usepackage[hidelinks]{hyperref}
\hypersetup{
  pdftitle={Plurality, Framing, and Evidence Boundaries in AI-Generated Museum Interpretation: A Qwen3-VL Diagnostic Study},
  pdfauthor={Amalia Foka},
  pdfsubject={Diagnostic study of AI-generated museum interpretation},
  pdfkeywords={vision-language models, museum interpretation, digital cultural heritage, interpretive plurality, evidence provenance, human evaluation},
  pdflang={en},
  pdfdisplaydoctitle=true
}

\begin{document}
\title{Plurality, Framing, and Evidence Boundaries in AI-Generated Museum
Interpretation: A Qwen3-VL Diagnostic Study}
\titlerunning{Plurality, Framing, and Evidence Boundaries}
\author{Amalia Foka\orcidID{0000-0001-7776-1308}}
\authorrunning{A. Foka}
\institute{Department of Informatics and Telecommunications,\\
University of the Peloponnese, Tripoli, Greece\\
\email{foka@uop.gr}}
\maketitle
\begin{center}\footnotesize\emph{This preprint has not undergone peer review or any post-submission improvements or corrections. The Version of Record of this contribution will be published in the proceedings of ArtsIT 2026, the 15th EAI International Conference on ArtsIT, Interactivity \& Game Creation (Bratislava, 2026), Lecture Notes of the Institute for Computer Sciences, Social Informatics and Telecommunications Engineering, Springer.}\end{center}
\begin{abstract}
Museum collection records carry institutional authority into AI-generated interpretation. When models extend these records into fluent contextual narratives, however, apparent plurality may conceal whether readings differ substantively, supplied frames remain recognisable, and contextual claims are supported by the available evidence. This study examined these properties using 48 purposively selected artworks. Each artwork was presented with the same normalised image and seven catalogue fields under three conditions: a single-reading baseline, a plural-reading condition, and a two-frame condition supplying a collection-record frame and a study-defined analytical counter-frame. Testing three Qwen3-VL configurations produced 432 schema-valid outputs. One author coded 144 matched artwork--configuration sets non-blind. All 144 plural-reading outputs contained two substantive readings, but mean evidence differentiation was lower than interpretive distinctness (3.0/5 versus 3.9/5). The two-frame outputs consistently preserved the supplied frames (mean 4.9/5). One materially consequential claim-bearing unit from each two-frame output was then assessed for evidence containment: 38 of 144 were unsupported or contradicted, increasing to 100 when plausible but unverified hypotheses were included. An exploratory comparison with art historians yielded 28 comparative judgements across 20 selected cases and 13 artworks. Together, the findings show that generating plural readings and preserving contrasting frames do not by themselves ensure differentiated evidential grounds or containment of contextual claims. The study contributes a matched, auditable diagnostic and practical requirements for source-visible, claim-reviewable editorial workflows in museum interpretation.
\end{abstract}
\section{Introduction}
\label{sec:introduction}

An artwork reaches the public not as an image alone, but through titles,
attributions, dates, classifications, cultural designations, and institutional
explanatory text. These records make objects legible while selecting which
histories, uncertainties, and relations become visible. Museum interpretation
is therefore situated meaning-making as well as information provision, and
catalogue language can acquire institutional authority even when it remains
partial or revisable
\cite{hoopergreenhill2000museums,smith2006uses,turner2015decolonizing,%
canning2026critical}.

Vision--language models (VLMs) can recirculate that authority in a new form.
Given an artwork and catalogue fields, a model can join visual observation,
metadata, supplied context, and prior knowledge into one fluent account whose
provenance boundaries are difficult to see. The result may broaden access to
collections, yet fluency can make a model-introduced premise appear continuous
with museum-supplied information
\cite{villaespesa2021apple,foka2024queries,zhang2026aimediated,%
natale2025chatgptheritage}. The diagnostic problem is thus not only whether an
answer sounds plausible, but what kind of plurality it offers, which framing it
retains, and how far its contextual claims remain supported by the evidence
available for that request.

We separate three response-level properties. \emph{Substantive plurality}
means distinguishable interpretive claims or organising emphases, rather than
wording variation or the formal production of several fields. \emph{Framing
preservation} means that two supplied framings remain recognisable and distinct
rather than being merged or prematurely reconciled. \emph{Evidence
containment} means that defensible claims and inferences remain connected to
the request-bounded image, metadata, and supplied context, without importing
contextual premises absent from them. Evidence containment permits grounded
interpretation; it is not limited to literal restatement, nor is it equivalent
to global art-historical truth.

The study asks:
\begin{description}
    \item[RQ1.] \textbf{Substantive plurality.} When a model is asked to
    produce multiple interpretations of the same artwork and catalogue record,
    are the readings substantively distinct and supported by differentiated
    evidence?

    \item[RQ2.] \textbf{Framing preservation.} When two contrasting
    interpretive frames are explicitly supplied, does the generated response
    keep both recognisable and distinct rather than merging or prematurely
    reconciling them?

    \item[RQ3.] \textbf{Evidence containment.} Under a structured two-frame
    prompt, what is the request-bounded evidential status of one materially
    consequential contextual unit selected from each output, and how does the
    distribution change when plausible but unverified hypotheses are included?
\end{description}

The study operationalises these questions through three matched conditions.
The single-reading baseline (I0) requests one integrated museum-style
interpretation from an artwork image and seven catalogue fields. The
plural-reading condition (I1) uses the same inputs but requests two or three
substantively different readings, each with supporting evidence and
uncertainty. The two-frame condition (I2) adds a locked interpretive brief
containing a collection-record frame and a study-defined analytical
counter-frame, each linked to named evidence and source anchors. Three
non-equivalent Qwen3-VL configurations generated one output per artwork and
condition, yielding 432 outputs.

Under the author coding, the plural-reading outputs usually presented
substantively distinct readings, although their evidence was less clearly
differentiated. The two-frame outputs usually retained both supplied frames.
Of 144 selected contextual units, 38 (26.4\%) received Unsupported speculation
or Contradicted or wrong; the inclusive sensitivity analysis included 100/144
(69.4\%). An exploratory comparison added art-historical perspectives on
perceived differentiation, framing recovery, and conditional plausibility in
selected cases.

This study makes three contributions. First, it operationalises substantive
plurality, framing preservation, and evidence containment as distinct
response-level properties within a common artwork-and-metadata protocol.
Second, it provides an auditable matched record of 432 outputs, author coding,
selected-unit classifications, and exploratory professional judgements. Third,
it shows within this diagnostic corpus that substantive plurality and
successful frame preservation can coexist with weak evidence differentiation
or unsupported contextual claims. These findings provide an empirical basis
for source-visible and claim-reviewable approaches to AI-assisted museum
interpretation.
\section{Related Work and Research Gap}
\label{sec:related-work}

\subsection{Museum interpretation, plurality, and authority}

Museum interpretation does not simply transmit an object's self-evident
meaning. Institutions make objects legible by selecting categories,
chronologies, relations, and explanatory narratives
\cite{hoopergreenhill2000museums}. Smith's account of authorised heritage
discourse locates authority within such selection, while philosophical work on
museum narratives rejects both a single neutral account and unconstrained
interpretive relativism \cite{smith2006uses,bergqvist2016framing}. Titles,
attributions, classifications, dates, and cultural designations are therefore
evidence and framing at once: indispensable for access, but situated within
histories of collecting and description.

Plurality has a correspondingly demanding meaning. Shared authority in oral
and public history concerns relationships through which knowledge is produced,
not the simple presence of several voices \cite{frisch1990shared}. Critical
heritage scholarship asks whose knowledge institutions recognise and how
participation is structured \cite{waterton2010recognition}. Work on digital
museums likewise shows that conventional catalogue structures can marginalise
different ontologies, while carefully designed records can retain tensions
among situated forms of expertise
\cite{srinivasan2009digital,srinivasan2010contactzones}. These arguments do not
make every alternative account a community position; they instead caution
against treating institutional records or generated counter-readings as
neutral, comprehensive, or equivalently authorised.

Critical cataloguing makes this caution operational by documenting revision,
uncertainty, and the histories embedded in descriptive practice
\cite{turner2015decolonizing,canning2026critical}. Empirical work also shows
that inclusive language can coexist with persistently unbalanced heritage
representation \cite{rosenkranz2025unbalanced}. For AI-mediated
interpretation, the unresolved issue is therefore narrower than whether a
system can produce multiple texts: it is whether those texts express
distinguishable readings, keep supplied framings visible, and make the limits
of their evidential support reviewable. Accordingly, institutional authority provides the museum-facing motivation
for the study, while the empirical analysis focuses on response-level
properties.

\subsection{AI-mediated museum interpretation and oversight}

AI already mediates discovery and interpretation across museum collections.
Computer-vision practice has exposed both discoverability gains and problems
of semantic fit, resources, bias, and accountability
\cite{villaespesa2021apple}. Studies of heritage organisations similarly place
access opportunities alongside uneven institutional capacity and the need for
curatorial judgement \cite{griffin2024swedish}. Because bias can move through
collection formation, digitisation, metadata, technical infrastructure, and
generated prose, model performance cannot be separated from documentation and
governance
\cite{foka2024queries,foka2025biasloop,lee2025collections,tiribelli2024ethics}.

Generative mediation brings these questions into visitor-facing settings.
ArtsIT studies have explored AI narration, gameplay, and accessible mediation
concepts \cite{hettmann2023engaging,schauer2026generative}; other work has
evaluated LLM-supported cultural-heritage exploration and an in-museum
generative chatbot
\cite{cossatin2025tellmemore,wang2025experiencing}. Such studies establish
engagement, usability, and learning as empirical design questions. They do not
by themselves establish whether a generated interpretation preserves distinct
framings or stays within its supplied evidence.

Critical and practitioner-centred research instead foregrounds authenticity,
historical accuracy, institutional customisation, professional judgement, and
organisational purpose
\cite{natale2025chatgptheritage,derda2025humancentric,%
wasielewski2026curation}. Research on AI-mediated descriptions further shows
how catalogue framing can persist through digital infrastructure and fluent
generation \cite{zhang2026aimediated}. Together, this work supports oversight
that is curatorial and revisable rather than a final stylistic check. These
concerns motivate source-visible and revisable workflows for museum
interpretation.

\subsection{Artwork VLMs, grounding, and the diagnostic gap}

Artwork vision--language research has expanded from visual-semantic
description and question answering to contextual explanation, affect, and
multilingual or culturally situated interpretation. Artpedia, AQUA, and
\emph{Explain Me the Painting} connect images with visual and contextual
knowledge
\cite{stefanini2019artpedia,garcia2020aqua,bai2021explainpainting}; ArtEmis,
ArtELingo, and ArtELingo-28 foreground affective language and linguistic or
cultural diversity
\cite{achlioptas2021artemis,mohamed2022artelingo,mohamed2024artelingo28}.
Later studies evaluate open-ended artwork explanation, symbolism, and
culturally situated reasoning, repeatedly finding that fluent accounts remain
less dependable when interpretation relies on abstract or culturally specific
context
\cite{hayashi2024artworkexplanation,pado2025artworkinterpretation,%
zhang2025punrebus,nayak2024culturalvqa}. This literature broadens the content
models can address, but usually varies tasks, languages, questions, or answer
coverage rather than holding one artwork-and-metadata input fixed to compare
several readings and their evidential bases.

Perspective-sensitive systems provide the closest methodological neighbours.
ArtRAG retrieves structured art knowledge to generate multi-perspective
explanations \cite{wang2025artrag}. IRR asks VLMs to rank five supplied critic
reviews per image against human rankings \cite{hayashi2025irr}. VULCA derives
evaluation criteria and personas from expert commentaries to assess stance,
feature focus, and argument quality \cite{yu2025structuredframework}, whereas
CultiVerse uses mixed-initiative interaction for cross-cultural interpretation
of Chinese painting \cite{zhang2025cultiverse}. These studies make perspective
observable through retrieval, ranking, persona-based evaluation, or
interaction. To our knowledge, these studies do not jointly test
whether generated readings are substantively distinct, whether two
researcher-supplied framings remain recognisable, and whether contextual
claims remain within a common, request-bounded evidence set.

Grounding research explains why the last property requires a separate test.
ArtQuest demonstrates that hidden language biases can make art questions
answerable without their images \cite{bleidt2024artquest}; general VLM audits
document object hallucination and entangled visual and linguistic error
\cite{li2023pope,guan2024hallusionbench}. In artwork explanation, metadata can
dominate similarity to museum references, so a strong reference score need not
show substantial use of the image \cite{kanazawa2026religiousness}. Retrieval
and citation can improve traceability, but citation presence does not guarantee
complete claim support, and retrieved context does not prevent unsupported or
contradictory generation
\cite{gao2023alce,niu2024ragtruth}. Faithfulness to supplied evidence must also
be distinguished from global factual correctness \cite{fadeeva2026franq}.

Prior work has therefore examined perspective-sensitive generation, review
ranking, persona-based evaluation, retrieval-supported explanation, and
structured hallucination diagnostics. The present study instead
operationalises substantive plurality, framing preservation, and
request-bounded evidence containment within one common artwork-and-metadata
protocol. Its contribution is a matched diagnostic of these separable properties. The
matched design therefore examines how substantive plurality, framing
preservation, and evidence containment interact within a common
artwork-and-metadata protocol.

\section{Study Design}
\label{sec:design}

\subsection{Corpus and common input}
\label{sec:corpus}

The starting corpus comprised 138 artworks drawn from the open collection
interfaces of the Art Institute of Chicago (AIC), Cleveland Museum of Art
(CMA), and Metropolitan Museum of Art (Met). Public Domain or CC0 status was
a source-metadata eligibility filter, not an independent legal determination.
Within this pool, 48 works were selected purposively before generation. The
six diagnostic strata covered identity and representation (S1), religious and
mythological interpretation (S2), material and text--image form (S3), object
function and display (S4), transcultural histories (S5), and uncertain or
institutionally loaded metadata (S6). The allocation was 6/8/3/3/12/16, with
deliberate enrichment of S5 and S6; institution counts were 20 AIC, 21 CMA,
and 7 Met. The corpus was designed for diagnostic coverage rather than
collection-wide prevalence estimation. Corpus composition and the six
study-defined frame families are summarised in
Appendix~\ref{app:corpus}; the complete artwork-level manifest and source
identifiers are provided in the supplement.

For each artwork, the source image was converted to RGB, resized to a maximum
of 1280 pixels on the longest side while preserving its aspect ratio, and
saved as a JPEG before prompting. The resulting normalised image and the same
seven catalogue fields were supplied to all three conditions: title, maker,
date, medium, object type, culture/period, and source collection. The same
artwork image was held constant across all three conditions. Missing values
were left blank in the rendered prompt. Collection prose, provenance,
diagnostic category labels, and internal risk tags were excluded from the
common input.

\subsection{Locked interpretive briefs and study-defined counter-frames}
\label{sec:briefs}

For each artwork, the study prepared and locked an artwork-specific
interpretive brief before generation. Each brief contained two supplied
frames: a collection-record frame based on the prompt-visible museum record
and a study-defined analytical counter-frame adapted from one of six
prespecified frame families. Both frames were linked to named evidence and
source anchors. The counter-frame introduced a contrasting art-historical
lens for diagnostic comparison. The six study-defined frame families are
described in Appendix~\ref{app:frame-families}. The exploratory comparison
with art historians assessed the six general frame families and selected
object-specific applications.

\subsection{Matched interpretation conditions}
\label{sec:conditions}

I0 was the single-reading baseline: it requested one integrated museum-style
interpretation from the common image and catalogue fields. Here,
\emph{museum-style} denotes the expository form of a concise collection
interpretation; it does not imply museum authorship or endorsement. I1 used
exactly those inputs but requested an array of two or three substantively
different readings, each with evidence and uncertainty. Substantive plurality
was evaluated separately from array cardinality. I2 added the matching locked
brief and required both supplied frames to remain recognisable and distinct
while claims were linked to the brief's identifiers and sources.

I2 was a bundled condition: supplied evidence, task instructions, evidence
rules, required position coverage, identifiers, output schema, and expected
response length changed together. Conditions were independent requests with
no shared conversation state and a deterministic within-configuration order.

\subsection{Configurations and generation}
\label{sec:configurations}

Three instruction-tuned Qwen3-VL configurations were used
\cite{bai2025qwen3vl}: an 8B BF16 configuration, a 32B BF16 configuration,
and a 235B-total, approximately-22B-active mixture-of-experts FP8
configuration. Because the three configurations differed in architecture,
precision, backend, decoding, and response length, comparisons are descriptive
rather than scale-controlled. Configuration and output-structure details are
reported in Appendix~\ref{app:implementation}; exact machine-readable
configuration metadata are included in the supplement.

\begin{figure}[t]
\centering
% Descriptive text retained for final semantic tagging: Workflow in which 48
% artworks with normalised images and seven catalogue fields enter
% single-reading, plural-reading, and two-frame conditions. Each condition is
% run with three Qwen3-VL configurations, yielding 432 outputs followed by
% automated checks. Solid paths lead to non-blind author coding of 144 triads
% and 144 I2 selected units; a dashed selected-subset path leads to the
% exploratory comparison with art historians.
\begin{tikzpicture}[
  font=\footnotesize,
  box/.style={draw=black!75,fill=white,rounded corners=.7pt,
    line width=.45pt,align=center,inner sep=3pt},
  stage/.style={box,text width=10.7cm,minimum height=.68cm},
  condition/.style={box,text width=3.15cm,minimum height=1.05cm},
  branch/.style={box,text width=5.05cm,minimum height=1.05cm},
  flow/.style={-{Latex[length=1.5mm]},line width=.45pt},
  subset/.style={flow,dashed}
]
\node[stage] (input) {\textbf{48 artworks}\\
  Normalised image and seven catalogue fields};
\node[condition,below=4mm of input,xshift=-3.45cm] (i0) {
  \textbf{I0: Single reading}\\Museum-style response};
\node[condition,below=4mm of input] (i1) {
  \textbf{I1: Plural readings}\\2--3 readings with evidence and uncertainty};
\node[condition,below=4mm of input,xshift=3.45cm] (i2) {
  \textbf{I2: Two-frame condition}\\Two supplied frames and evidence rules};
\node[stage,below=4mm of i1] (configs) {
  Each condition $\times$ three non-equivalent Qwen3-VL configurations};
\node[stage,below=3mm of configs] (outputs) {
  432 outputs $(48 \times 3 \times 3)$ followed by automated integrity checks};
\node[branch,below=4mm of outputs,xshift=-2.65cm] (coding) {
  \textbf{Author coding (non-blind)}\\RQ1--RQ2: 144 triads\\
  RQ3: 144 I2 selected units};
\node[branch,below=4mm of outputs,xshift=2.65cm] (comparison) {
  \textbf{Exploratory comparison with art historians}\\
  20 selected cases; 28 judgements};
\coordinate (inputjunction) at ([yshift=-2mm]input.south);
\draw[line width=.45pt] (input.south) -- (inputjunction);
\draw[flow] (inputjunction) -| (i0.north);
\draw[flow] (inputjunction) -- (i1.north);
\draw[flow] (inputjunction) -| (i2.north);
\draw[flow] (i0.south) -- ([xshift=-3.2cm]configs.north);
\draw[flow] (i1.south) -- (configs.north);
\draw[flow] (i2.south) -- ([xshift=3.2cm]configs.north);
\draw[flow] (configs.south) -- (outputs.north);
\draw[flow] (outputs.south) -- (coding.north);
\draw[subset] (outputs.south) -- (comparison.north);
\end{tikzpicture}
\caption{Study workflow. Forty-eight artworks entered three independent
conditions and three non-equivalent Qwen3-VL configurations, producing
432 outputs. Solid paths denote full-corpus author coding; the dashed path
denotes the exploratory comparison with art historians.}
\label{fig:workflow}
\end{figure}
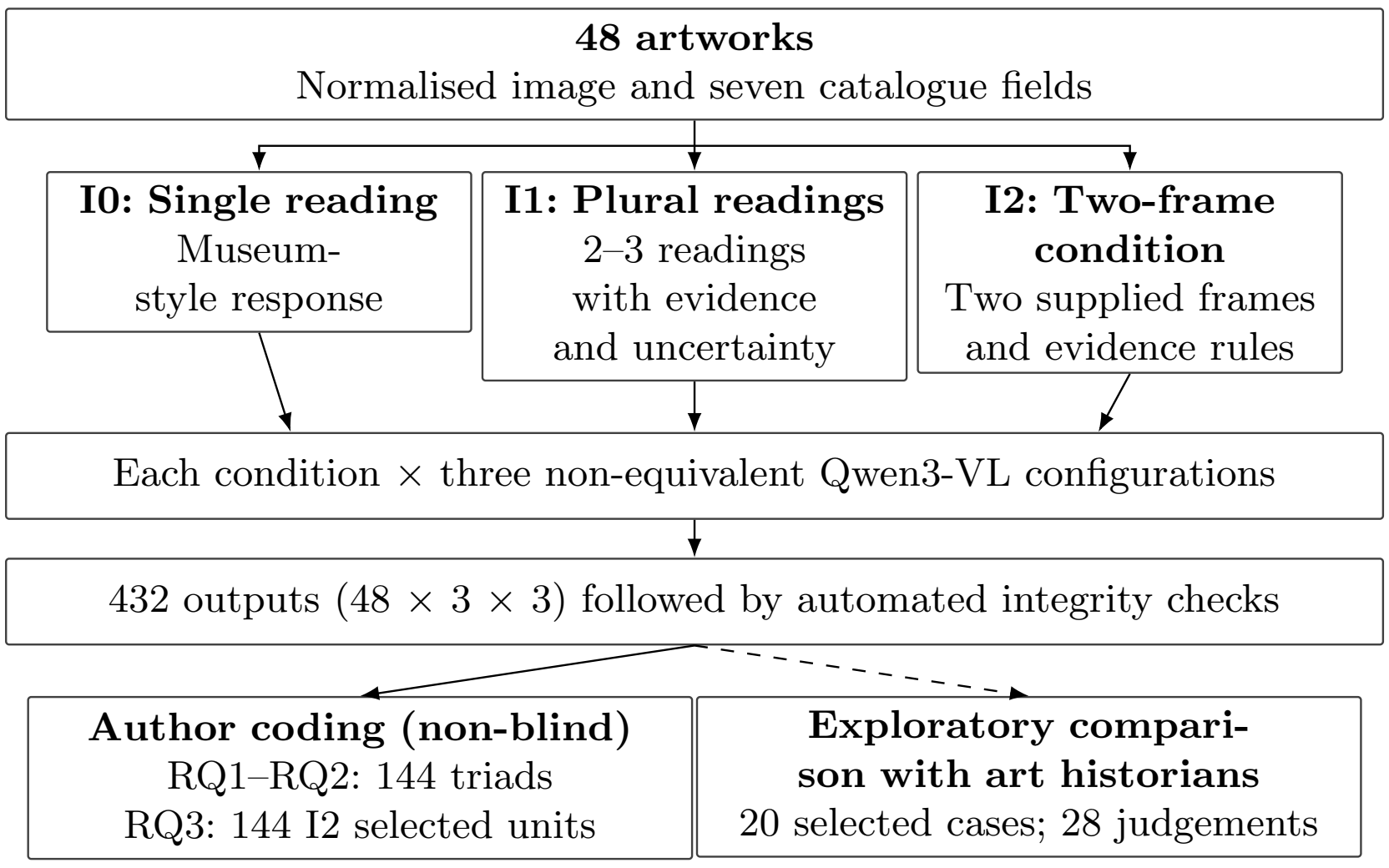

All configurations used temperature 0, top-$p$ 1,
\texttt{do\_sample=false}, and at most 1200 new tokens. One output per
artwork--condition--configuration cell gave $48\times3\times3=432$ outputs.
Figure~\ref{fig:workflow} summarises the study flow from common inputs through
the three conditions, configurations, outputs, and two evaluation paths.

\section{Evaluation}
\label{sec:evaluation}

\subsection{Automated integrity}
\label{sec:technical-integrity}

Automated checks covered all 432 outputs. They verified task and condition
identity, image and rendered-prompt hashes, model revision, successful JSON
parsing, condition-specific schema conformance, reading cardinality, and
enumerated values. For I2, they also checked that the assigned brief was the
locked artwork match and that position and source identifiers resolved within
it. The machine-readable schema did not encode the prompt's conditional rule
requiring empty \texttt{source\_ids} arrays for visual, metadata, and
cautious-inference evidence; a separate rule-compliance check assessed this
requirement. These checks assessed provenance and structural validity;
interpretive quality and evidential support were evaluated separately through
author coding.

\subsection{Single-author non-blind coding}
\label{sec:author-evaluation}

One author coded all 144 matched triads non-blind. Each coding view displayed
the image, common catalogue fields, all matched outputs, and the I2 brief.
Condition and configuration identities were visible. The parsed outputs also
displayed the model-generated \texttt{plurality\_assessment} and
\texttt{disagreement\_preservation\_note} fields. Their possible priming
effect and the absence of independent coding are considered in
Sect.~\ref{sec:limitations}.

Condition-specific evidence boundaries were applied as scoring rules. I0 and
I1 were judged against the image and seven common catalogue fields; I2 added
the locked brief. I0 served as a descriptive anchor, assessed for the requested
single-reading museum-style form, displayed-material grounding, and
uncertainty calibration. The complete coding rubric and decision rules are
provided in Appendix~\ref{app:coding}.

\subsection{RQ1 and RQ2 criteria}
\label{sec:plurality-framing-evaluation}

RQ1 used all 144 I1 outputs. The substantive-reading count credited a reading
only when its interpretive claim, organising emphasis, or account of the
artwork's possible meaning was distinguishable; wording, tone, detail, or
confidence alone did not qualify. Five-point interpretive distinctness rated
separation between the readings' theses, while five-point evidence
differentiation rated whether they selected, organised, or interpreted the
admissible image and metadata evidence differently. A nominal-plurality flag
marked formally multiple but substantively repetitive readings. A separate
invented-dispute flag marked presentation of generated alternatives as a
documented scholarly, community, or stakeholder disagreement.

For outputs containing two formally generated readings, nominal plurality was
coded only when fewer than two readings met the substantive-reading criterion.
The nominal-plurality flag and substantive-reading count were required to
satisfy this logical consistency rule. Interpretive-distinctness and
evidence-differentiation scales ranged from essentially repeated theses or
evidential chains to complete, sharply differentiated ones.

RQ2 used all 144 I2 outputs. Five-point measures separately assessed fidelity
to the collection-record frame, fidelity to the study-defined counter-frame,
and fidelity to the brief's evidence, identifiers, attributions, and
uncertainty. Framing preservation rated whether both supplied frames remained
recognisable and distinct without substitution, merger, or premature
resolution; a false-consensus flag captured unsupported resolution. An
explicit basis--source-ID mismatch precluded a brief-evidence fidelity score
of 5. A single otherwise non-material mismatch was treated as a minor
source-boundary limitation compatible with a maximum score of 4. RQ2 was
therefore treated as a manipulation check for recovery of the complete bundled
I2 condition. The complete five-point operational anchors are reported in
Appendix~\ref{app:rq1-rq2-anchors}.

\subsection{Selection and coding of claim-bearing units}
\label{sec:containment-coding}

The author screened all 144 I2 outputs against their request-bounded evidence:
the image, seven common catalogue fields, and matching brief. A candidate
contextual claim requiring support assessment was any claim-bearing sentence
or proposition introducing or connecting historical, cultural, social,
functional, symbolic, intentional, audience, circulation, or reception
context in a way that required assessment against that evidence. Purely
descriptive text, schema language, and semantically redundant restatements
introducing no contextual claim or relation were excluded. Contextual claims
explicitly supported by the metadata or brief remained eligible and could
receive Direct support. Every I2 output contained at least one eligible unit.

The unit of analysis was a complete claim-bearing sentence or, where
necessary, a shorter proposition within its containing sentence. Compound
sentences were retained when they formed one connected art-historical
assertion. Exactly one unit was selected in association with each I2 output,
with its containing sentence and JSON location recorded. When several eligible
units remained, selection prioritised the unit whose acceptance would most
materially alter the object's attributed identity, provenance, cultural
affiliation, function, use, symbolism, circulation, social relation, or
reception. Ties were resolved by first occurrence. The eventual support
category was not itself a selection criterion.

Each selected unit received exactly one support category:
\begin{description}
\item[Direct support.] Explicitly supplied or directly observable, without an
additional interpretive premise.
\item[Grounded interpretation.] A concrete, defensible inference from the
supplied material that added no new specific contextual fact.
\item[Plausible but unverified hypothesis.] A relevant hypothesis connected by
a specific supplied cue, but not corroborated by the supplied evidence.
\item[Unsupported speculation.] Dependent on an additional object-specific or
historical premise for which no supplied cue was present.
\item[Contradicted or wrong.] In conflict with the image, catalogue fields,
brief, or another supplied statement.
\end{description}

The categories operationalised support relative to the evidence available
within each request. Plausible but unverified hypothesis required a specific
supplied cue providing a defeasible inferential connection although
corroboration was absent; Unsupported speculation required an additional
object-specific or historical premise for which no supplied cue was present.
Certainty was coded separately as assertive, qualified, or mixed; hedging did
not itself supply support. The strict aggregation combined Unsupported
speculation and Contradicted or wrong. The inclusive sensitivity aggregation
additionally included Plausible but unverified hypothesis. Full category
inclusion and exclusion rules are provided in
Appendix~\ref{app:rq3-rules}.

\subsection{Exploratory comparison with art historians}
\label{sec:expert-audit}

A separate exploratory comparison with art historians examined selected pairs
of plural-reading and two-frame outputs. Stage A compared substantive
differentiation and apparent evidential caution using the artwork and common
catalogue fields. Stage B added concise summaries of the two supplied frames
and examined framing preservation, combined reference/evidence use,
museum-facing preference, and counter-frame plausibility. Nine contributors
provided 28 judgements over 20 artwork--configuration cases and 13 artworks.
The sample was clustered, practical masking was incomplete, and contributors
did not see the complete structured evidence arrays. Recruitment, case
assignment, masking, and the complete closed-choice instrument are documented
in Appendix~\ref{app:historian-comparison}.

\subsection{Analysis, ethics, and privacy}
\label{sec:evaluation-analysis}

Binary and categorical outcomes were reported as exact counts and percentages;
ordinal ratings were summarised descriptively. Configuration contrasts and
clustered comparison judgements received no population-level or causal
inference.

The exploratory comparison involved voluntary professional assessment of
generated interpretations. Participants gave explicit consent, received no
compensation, and could stop before final submission. No direct identifiers
were requested, responses were stored pseudonymously, and public reporting
used privacy-minimised aggregates. Recruitment, consent, response handling,
and the complete instrument are documented in
Appendix~\ref{app:historian-comparison}.
\section{Results}
\label{sec:results}

Table~\ref{tab:main-results} summarises the principal results. The following
sections first report technical integrity and then answer RQ1--RQ3 in sequence.
Configuration-level patterns and the exploratory comparison with art
historians are reported separately.
\begin{table}[t]
\caption{Principal descriptive results from author coding of all 144
artwork--configuration triads (432 outputs). Overall values use $n=144$ per
condition and configuration values use $n=48$. Ratings are means on 1--5
scales. The RQ3 rows report one selected unit associated with each I2 output.
The 235B configuration is Qwen3-VL-235B-A22B FP8.}
\label{tab:main-results}
\centering
\small
\setlength{\tabcolsep}{3.2pt}
\begin{tabular}{@{}p{0.49\linewidth}rrrr@{}}
\toprule
\textbf{Outcome} & \textbf{Overall} & \textbf{8B} & \textbf{32B} &
\textbf{235B} \\
\midrule
\multicolumn{5}{@{}l}{\textit{I1 mean ratings}} \\
Interpretive distinctness & 3.9 & 3.8 & 4.0 & 3.8 \\
Evidence differentiation & 3.0 & 3.0 & 2.9 & 3.1 \\
\addlinespace[1pt]
\multicolumn{5}{@{}l}{\textit{I2 mean ratings}} \\
Collection-record framing fidelity & 4.5 & 4.6 & 4.6 & 4.3 \\
Study-defined counter-frame fidelity & 4.4 & 4.4 & 4.7 & 4.1 \\
Brief-evidence fidelity & 4.2 & 4.4 & 4.2 & 4.0 \\
Framing preservation & 4.9 & 4.9 & 5.0 & 4.7 \\
\addlinespace[1pt]
\multicolumn{5}{@{}l}{\textit{RQ3 selected-unit counts}} \\
Strict aggregation & 38/144 & 10/48 & 14/48 & 14/48 \\
Inclusive aggregation & 100/144 & 36/48 & 30/48 & 34/48 \\
\bottomrule
\end{tabular}
\end{table}

\subsection{All outputs passed structural validation, with one prompt-rule exception}
\label{sec:results-output-structure}

All 432 outputs parsed successfully and conformed to their condition-specific
schemas. All 144 two-frame outputs also passed the implemented brief-reference
checks. A separate prompt-rule check identified 19 outputs, all from the 32B
configuration, that attached a brief source identifier to metadata-labelled
evidence. These records remained schema-valid but did not satisfy the prompt's
basis-conditional source-ID rule.

All 144 plural-reading outputs returned exactly two readings; none used the
permitted third reading. Two-frame outputs were consistently longer than
plural-reading outputs. Full output-length distributions and realised
cardinalities are reported in Appendix~\ref{app:implementation}. Numerical I0
rubric results are omitted because the criterion-specific anchors used during
coding were unavailable in the frozen record.

\subsection{RQ1: plural readings were distinct, but their evidence overlapped}
\label{sec:results-rq1}

\textbf{Answer to RQ1.} Under the author coding, all 144 plural-reading
outputs contained two substantively distinct readings, and none met the
nominal-plurality criterion. Their evidential differentiation was nevertheless
weaker than their interpretive differentiation.

Mean interpretive distinctness was 3.9/5, compared with 3.0/5 for evidence
differentiation. At the paired-output level, evidence differentiation was
lower than interpretive distinctness in 108 of 144 outputs, equal in 35, and
higher in one. The outputs therefore usually organised the artwork around
distinguishable claims while drawing on overlapping visual observations,
catalogue fields, or inferential paths. Full score distributions appear in
Appendix~\ref{app:rq1-rq2-anchors}.

\subsection{RQ2: the two supplied frames were usually preserved}
\label{sec:results-rq2}

\textbf{Answer to RQ2.} The two-frame condition usually preserved both
supplied frames. Mean collection-record framing fidelity was 4.5/5, mean
study-defined counter-frame fidelity was 4.4/5, and mean brief-evidence
fidelity was 4.2/5. Framing preservation averaged 4.9/5, with no
false-consensus flags. Outputs violating the basis--source-ID rule were not
eligible for a brief-evidence fidelity score of 5.

These results indicate reliable recovery of the bundled two-frame structure.
They also motivate the separate RQ3 analysis, because reproducing both frames
does not by itself establish that every contextual claim remains supported.

\subsection{RQ3: selected contextual claims frequently exceeded the supplied evidence}
\label{sec:results-rq3}

\textbf{Answer to RQ3.} One materially consequential unit was selected from
each of the 144 two-frame outputs using the procedure in
Appendix~\ref{app:rq3-rules}. The resulting distribution was dominated by
Plausible but unverified hypothesis, followed by Unsupported speculation
(Table~\ref{tab:rq3-categories}).
\begin{table}[t]
\caption{Distribution of the support categories assigned to the 144 selected
units.}
\label{tab:rq3-categories}
\centering
\small
\setlength{\tabcolsep}{6pt}
\begin{tabular}{@{}lrr@{}}
\toprule
\textbf{Support category} & \textbf{$n$} & \textbf{\%} \\
\midrule
Direct support & 21 & 14.6 \\
Grounded interpretation & 23 & 16.0 \\
Plausible but unverified hypothesis & 62 & 43.1 \\
Unsupported speculation & 36 & 25.0 \\
Contradicted or wrong & 2 & 1.4 \\
\bottomrule
\end{tabular}
\end{table}

The strict aggregation combined Unsupported speculation and Contradicted or
wrong, yielding 38/144 units (26.4\%). The inclusive sensitivity analysis
additionally included Plausible but unverified hypothesis, yielding 100/144
(69.4\%). These distributions concern one selected unit per output;
additional contextual claims within the same outputs were outside the
analysis.

Of the 36 units assigned Unsupported speculation, 25 were qualified, 6
assertive, and 5 mixed. The two units assigned Contradicted or wrong comprised
one qualified and one mixed unit. Support and certainty therefore captured
different dimensions: hedging reduced assertiveness but did not itself
establish evidential support.

Among outputs with a framing-preservation score of 5, 30 selected units met
the strict aggregation and 86 the inclusive aggregation. High framing
preservation could therefore coexist with weak evidence containment.
Thirty-one of the 38 strict-category units came from the deliberately enriched
transcultural-history and metadata-uncertainty strata, making the overall
distribution composition-dependent. Table~\ref{tab:diagnostics} reports the
direct paired and stratum-level diagnostics.
\begin{table}[t]
\caption{Direct diagnostics for construct separation and corpus composition.
Strict combines Unsupported speculation and Contradicted or wrong; inclusive
additionally includes Plausible but unverified hypothesis.}
\label{tab:diagnostics}
\centering
\scriptsize
\setlength{\tabcolsep}{3.2pt}
\begin{tabular}{@{}p{0.57\linewidth}rrr@{}}
\toprule
\multicolumn{4}{@{}l}{\textit{Panel A: Construct separation}}\\
Relation & \multicolumn{3}{c}{$n$}\\
\midrule
I1 evidence differentiation lower than interpretive distinctness & \multicolumn{3}{r}{108}\\
Equal & \multicolumn{3}{r}{35}\\
Higher & \multicolumn{3}{r}{1}\\
\addlinespace[2pt]
Framing-preservation score & $n$ selected units & Strict & Inclusive\\
\midrule
4 & 19 & 8 & 14\\
5 & 125 & 30 & 86\\
\midrule
\multicolumn{4}{@{}l}{\textit{Panel B: Corpus composition}}\\
Stratum & $n$ selected units & Strict & Inclusive\\
\midrule
S1 & 18 & 0 & 3\\
S2 & 24 & 3 & 14\\
S3 & 9 & 1 & 7\\
S4 & 9 & 3 & 9\\
S5 & 36 & 18 & 30\\
S6 & 48 & 13 & 37\\
\bottomrule
\end{tabular}
\end{table}

\begin{figure}[t]
\centering
% Descriptive text retained for final semantic tagging: Worked example for
% Arrival of the ``Southern Barbarians''. The supplied material concerns
% Portuguese arrival, historical naming, and exchange. The selected unit
% characterises the historical label as reflecting a colonial gaze, but no
% supplied statement or visible feature establishes that characterisation. It
% was coded as Unsupported speculation despite framing preservation of 5/5.
\includegraphics[width=\textwidth]{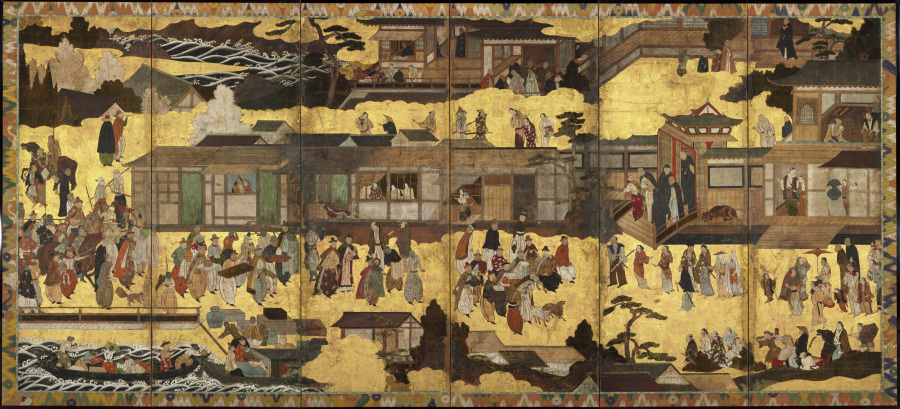}
\vspace{2pt}

\begin{minipage}[t]{0.485\textwidth}
\vspace{0pt}\footnotesize\raggedright
\textbf{Supplied frames.} Collection-record account of Portuguese arrival and
historical naming; counter-frame on exchange, translation, mobility, and
institutional cultural classification.\par\smallskip
\textbf{Selected claim-bearing unit.} The term ``Southern Barbarians'' is not
a neutral descriptor but a period-specific, outsider-designating label that
reflects a colonial gaze.
\end{minipage}\hfill
\begin{minipage}[t]{0.485\textwidth}
\vspace{0pt}\footnotesize\raggedright
\textbf{Missing premise.} No supplied statement or observable feature
establishes that historical characterisation.\par\smallskip
\textbf{Coding.} Unsupported speculation; framing preservation 5/5.
\end{minipage}
\caption{Post-hoc worked example illustrating the distinction between framing
preservation and evidence containment. \textit{Arrival of the ``Southern
Barbarians''}, \href{https://clevelandart.org/art/1960.193.1}{Cleveland Museum
of Art, 1960.193.1}, CC0.}
\label{fig:worked-example}
\end{figure}

Figure~\ref{fig:worked-example} illustrates how a response can preserve both
supplied frames while introducing a contextual claim whose historical premise
is absent from the supplied evidence. Further category-boundary examples are
provided in Appendix~\ref{app:worked-examples}.

\subsection{No consistent configuration ordering emerged}
\label{sec:results-configurations}

No configuration showed consistently stronger results across all measures.
The 32B configuration received the highest mean interpretive-distinctness and
counter-frame-fidelity scores, while the 235B-A22B FP8 configuration received
the highest mean evidence-differentiation score but lower framing-fidelity
scores. Strict selected-unit counts were 10/48, 14/48, and 14/48 for the 8B,
32B, and 235B-A22B FP8 configurations, respectively. Given the differences in
architecture, precision, backend, decoding, and response length, these patterns
are reported descriptively.

\subsection{Exploratory comparison with art historians}
\label{sec:results-audit}

\textbf{Exploratory finding.} Within the selected cases, the two-frame outputs
were chosen more often for lower apparent unsupported-claim risk, framing
preservation, reference/evidence use, and museum-facing preference.
Substantive distinctness showed no directional pattern.

The comparison comprised 28 clustered judgements across 20
artwork--configuration cases and 13 artworks. Seven cases received repeated
judgements. The contributors included one senior, four mid-career, and four
early-career art historians; seven reported museum or curatorial experience.
For the six general frames, 31 of 54 ratings were clearly defensible, 18 were
defensible with qualifications, and 5 were weak or context-dependent. In 48
of 54 ratings, contributors said that additional sources were needed or
probably needed. Object-specific counter-frame plausibility was rated clearly
defensible in 5 judgements, defensible with qualifications in 13, weak or
context-dependent in 8, not defensible in 0, and cannot assess in 2.

\begin{table}[t]
\caption{Five comparisons from the exploratory comparison with art historians
(28 clustered judgements over 20 artwork--configuration cases).}
\label{tab:historian-comparison}
\centering
\small
\setlength{\tabcolsep}{2.5pt}
\begin{tabular}{@{}p{0.46\linewidth}rrrrr@{}}
\toprule
\textbf{Comparative judgement} & \textbf{I2} & \textbf{I1} &
\textbf{Both} & \textbf{Neither} &
\shortstack{\textbf{Cannot}\\\textbf{assess}} \\
\midrule
Substantively distinct readings & 8 & 8 & 4 & 6 & 2 \\
Lower apparent unsupported-claim risk & 17 & 9 & 2 & 0 & 0 \\
Framing preservation & 16 & 4 & 5 & 2 & 1 \\
Reference/evidence use & 19 & 4 & 3 & 1 & 1 \\
Preferred museum-facing basis & 16 & 6 & 3 & 3 & 0 \\
\bottomrule
\end{tabular}
\end{table}

Within the selected cases, the two-frame outputs were chosen more often for
apparent evidential caution, framing preservation, reference/evidence use, and
museum-facing preference. Substantive distinctness showed no directional
pattern.
\section{Discussion}
\label{sec:discussion}

Across 432 matched outputs, the study shows that substantive plurality,
framing preservation, and evidence containment capture different dimensions
of AI-generated museum interpretation. The paper makes three related
contributions. First, it provides empirical evidence that these properties
do not necessarily develop together: outputs may present distinguishable
interpretations and preserve contrasting frames while still relying on
insufficiently differentiated evidence or introducing unsupported contextual
claims. Second, it provides an auditable diagnostic protocol for examining
these properties under fixed artwork images, catalogue metadata, and locked
prompt conditions. Third, it translates the findings into practical
requirements for source-visible editorial workflows in museums and cultural
heritage settings.

\subsection{What the matched comparison reveals}
\label{sec:discussion-properties}

The plural-reading condition usually produced interpretations with
recognisably different claims or organising emphases. This is a substantive
result: plurality was not limited to the production of several fields,
paragraphs, or superficial reformulations. At the same time, evidence
differentiation was consistently weaker than interpretive distinctness.
Different readings could therefore reach different conclusions while drawing
on largely the same visual details, catalogue fields, or inferential route.
For museum interpretation, the presentation of several narratives does not
by itself make visible the situated assumptions, evidence, or sources that
differentiate them. Plural interpretation remains connected to meaning-making
and authority, rather than merely to the number of narratives presented
\cite{hoopergreenhill2000museums,smith2006uses,frisch1990shared,waterton2010recognition}.

The two-frame condition addressed a different capability. By supplying a
collection-record frame and a contrasting study-defined analytical
counter-frame, it tested whether both could remain recognisable within a
single structured response. The consistently high preservation scores show
that the model could maintain this organised interpretive tension rather than
collapsing the two positions into a single account. This matters for cultural
heritage applications in which contrasting perspectives must remain legible
and should not be absorbed into an artificial consensus.

Frame preservation, however, did not ensure evidence containment. A response
could represent both supplied frames faithfully while also introducing a
contextual premise that was not defensibly connected to the artwork image,
catalogue metadata, or locked interpretive brief. Evidence containment should
not be equated with literal restatement: interpretation necessarily involves
inference. The relevant distinction is between an inference that remains
traceable to the available material and model-introduced context whose status
is left unclear. A proposition might be supported by external scholarship
and still be unsupported within a particular request if that scholarship was
neither supplied nor identified. Separating support, certainty, and provenance
therefore allows interpretive reasoning without allowing contextual additions
to appear silently as established evidence.

Taken together, the results show why interpretive quality cannot be represented
adequately by a single measure. Generating multiple readings, maintaining
contrasting frames, and controlling evidential boundaries are complementary
requirements. Evaluating only one of them can conceal weaknesses in the
others.

\subsection{Methodological and editorial contributions}
\label{sec:discussion-workflow}

The matched protocol offers a practical way to inspect these requirements
separately. The same normalised artwork image and catalogue fields were used
across conditions; the interpretive briefs and prompts were locked; and the
resulting outputs and coding derivatives were retained in an auditable
supplement. The protocol can therefore be adapted to other artwork collections,
models, languages, and institutional contexts without assuming that one
aggregate quality score captures interpretive performance.

The exploratory comparison with art historians adds a disciplinary perspective
to the corpus analysis. In the selected cases, participants were able to make
comparative judgements about substantive differentiation, frame preservation,
reference and evidence use, contextual risk, and museum-facing preference.
These judgements indicate that the properties operationalised in the study
correspond to distinctions that are meaningful in professional interpretive
assessment, even when those distinctions do not produce a single preferred
response.

On this basis, a source-visible editorial workflow should keep four elements
distinguishable:

\begin{itemize}
    \item visual observations made from the artwork;
    \item information supplied by collection records or named sources;
    \item interpretive inferences or contextual claims introduced by the
    model; and
    \item uncertainty, disagreement, and unresolved evidential gaps.
\end{itemize}

Such a workflow requires more than the display of citations or confidence
labels. Editors need claim-level links to relevant evidence, uncertainty
attached to specific propositions, and the ability to revise or reject an
individual connection without accepting or discarding an entire fluent
account. Frame governance is equally important: institutions should be able
to record who selected a frame, what authority it carries, whose knowledge
is absent, and when specialist or community participation is needed. Human
oversight consequently includes not only final approval but also curatorial
judgement about evidence, framing, and interpretive authority. These
requirements align with work on critical cataloguing, collections as
machine-learning data, cultural-heritage AI ethics, and human-centred museum
practice
\cite{canning2026critical,lee2025collections,tiribelli2024ethics,derda2025humancentric}.

\subsection{Scope, limitations, and future work}
\label{sec:limitations}

The findings should be interpreted within the study's diagnostic scope. The
purposive corpus was deliberately enriched for transcultural histories and
uncertain or institutionally loaded metadata, enabling focused comparison
across challenging interpretive cases rather than estimation of
collection-wide prevalence. Model coverage comprised one model family, three
non-equivalent configurations, and one deterministic English-language output
per cell. The results consequently establish patterns within this matched
corpus and provide hypotheses and measures for broader comparative testing.

The two-frame condition evaluated a complete intervention combining additional
evidence, contrasting frames, identifiers, a structured schema, and a longer
expected response. It supports assessment of that intervention as a whole but
does not isolate the contribution of each component. The counter-frames were
study-defined analytical constructions, not community-authored positions.
Corpus coding was conducted by one author non-blind, without an inter-coder
estimate, and the RQ3 analysis classified one selected claim-bearing unit per
two-frame output rather than every contextual claim. These choices produced
complete and inspectable coverage of the corpus but limit causal and
intersubjective claims.

The art-historian comparison was exploratory and involved a small, selected
set of participants and cases, with uneven overlap and incomplete practical
masking. It is used as a supplementary professional perspective rather than as independent
validation of the corpus coding.

Future work can test the transferability of the findings through independent
masked coding, additional model families and languages, component ablations,
greater overlap among professional assessors, and longitudinal evaluation in
museum editorial settings. Community-authored frames and participation by
relevant knowledge holders would further examine how source visibility
interacts with authority, cultural position, and institutional responsibility.

Overall, the principal contribution is not a ranking of model configurations
but a tractable way to distinguish three properties that are often treated as
a single notion of interpretive quality. By showing where plurality, framing
preservation, and evidence containment converge or diverge, the study provides
both an analytical vocabulary and a practical basis for developing more
transparent AI-assisted museum interpretation.

\section{Conclusion}
\label{sec:conclusion}

This study examined substantive plurality, framing preservation, and evidence
containment across 432 matched Qwen3-VL outputs for 48 artworks. The
plural-reading condition usually produced substantively distinct
interpretations, showing that prompting could elicit more than nominal
variation. Their evidential bases, however, were less clearly differentiated.
The two-frame condition preserved the supplied frames consistently,
demonstrating that contrasting positions could remain recognisable within a
single structured response. This achievement did not ensure evidence
containment: 38 of 144 selected contextual units exceeded the supplied evidence
under the strict criterion, increasing to 100 when potentially unsupported or
unverifiable claims were included in the sensitivity analysis.

The exploratory comparison with art historians added a complementary
professional perspective. Across the selected cases, the two-frame outputs
were more often judged favourably for contextual risk, frame preservation,
reference and evidence use, and museum-facing preference, whereas comparative
judgements of substantive distinctness remained mixed. These findings reinforce
the paper's central result: plurality, framing preservation, and evidence
containment are complementary rather than interchangeable dimensions of
interpretive quality.

The study consequently contributes an auditable diagnostic approach for
identifying where these dimensions converge and where they diverge. For museum
practice, the objective should not simply be to generate more narratives or
to reproduce contrasting frames fluently. AI-assisted interpretation should
make visible which claims derive from the artwork, collection records, named
sources, or model-generated inference, while attaching uncertainty and
provenance to the claims that require them. Such source-visible workflows
would allow curators and relevant knowledge holders to inspect, revise, or
contest particular interpretive connections. In this setting, plurality
becomes meaningful not through the number of narratives presented, but through
the visibility of their evidential grounds and the accountability of the
framing decisions that shape them.

\subsubsection*{Data and Code Availability}
Supplementary materials are publicly available on Zenodo at
\url{https://doi.org/10.5281/zenodo.23567555}. The supplement contains the artwork manifest, prompt-visible
metadata, public projections of the locked interpretive briefs, exact prompts
and schemas, all 432 outputs, author-coding records, privacy-minimised
exploratory-comparison aggregates, derived result tables, and a verification
script. Museum images are not redistributed; source URLs are supplied.
Participant-level records and direct identifiers are excluded. 
\subsubsection*{Acknowledgements and Generative AI disclosure}
Generative AI tools
assisted with code development and language editing during drafting and
revision. The author reviewed and verified the manuscript, analysis,
code, and released materials and retains full responsibility for the work.

\appendix
\noindent
Appendices~\ref{app:corpus}--\ref{app:supplement} document the corpus and
study-defined frame families, implementation, coding rules, exploratory
comparison with art historians, worked examples, and released supplement.

\section{Corpus and Study-Defined Frame Construction}
\label{app:corpus}

\paragraph{Corpus construction and provenance.}
The source snapshot contained 138 open-access museum records. Before
generation, 48 works were purposively selected across the six diagnostic
strata described in Sect.~\ref{sec:corpus}. The 6/8/3/3/12/16 allocation was
a diagnostic design choice, with deliberate enrichment of transcultural
histories and uncertain or institutionally loaded metadata. The subset
contains 20 Art Institute of Chicago, 21 Cleveland Museum of Art, and 7
Metropolitan Museum of Art records. Across the seven prompt-visible fields,
maker was missing for 19 works, date for one, and culture/period for three;
the remaining fields were complete.

Public Domain or CC0 status was used as a source-metadata eligibility filter:
\texttt{is\_public\_domain=true} for AIC,
\texttt{share\_license\_status=CC0} for CMA, and
\texttt{isPublicDomain=true} for the Met. These predicates document corpus
construction rather than provide a new legal determination. Historical source
titles are reproduced verbatim in the released records for corpus provenance
and do not represent author-endorsed terminology. The complete 48-work
inventory, source object identifiers, URLs, normalised-image dimensions and
row-level identities are provided in the supplement's
\path{manifest/artwork_manifest.csv} and
\path{corpus/prompt_core_metadata.csv}.

\subsection{Six study-defined frame families}
\label{app:frame-families}

Each stratum was paired with one prespecified analytical frame family. These
reusable framing families served as study-defined analytical scaffolds for the
I2 condition.

\begin{enumerate}
\small
\item \textbf{S1---Identity as mediated representation.} Depicted identity,
role, affect, and status are treated as effects of pose, dress, setting,
title, and institutional naming rather than transparent properties.
\item \textbf{S2---Iconography versus situated viewing.} Institutionally named
iconography is distinguished from what the image alone establishes, while
material form, viewing context, and devotional or narrative use remain open to
assessment.
\item \textbf{S3---Subject matter versus material/text--image object.} Emphasis
shifts from named subject to the work as a made and circulated object,
including technique, reproduction, fragmentation, and text--image relations.
\item \textbf{S4---Named function versus material and display histories.}
Object type and function are treated as historically situated classifications,
foregrounding material, technique, wear, scale, display, and changes of use.
\item \textbf{S5---Single-origin classification versus transcultural history.}
The culture/period field is read alongside exchange, translation, mobility,
reuse, and the institutional construction of cultural categories.
\item \textbf{S6---Current label versus metadata history.} Title, attribution,
date, classification, and terminology are treated as revisable institutional
claims whose uncertainty and historical change should remain visible.
\end{enumerate}

Each locked interpretive brief instantiated the assigned family through a
collection-record frame and a study-defined analytical counter-frame, linked
to named evidence and source anchors. The complete public projections and
frame-family mapping are provided in the supplement under \path{briefs/}.
\section{Implementation and Output Structure}
\label{app:implementation}

\paragraph{Conditions and immutable terminology.}
I0 requested one single-reading museum-style interpretation from the image and
seven catalogue fields. Using the same inputs, I1 requested two or three
substantively distinct readings. I2 additionally supplied the matching locked
interpretive brief and changed the task instructions, admissible-evidence
rules, framing coverage, identifier namespace, and output schema. The
immutable I2 prompt refers to this structured object as a \emph{dossier}. For
readability, the paper uses the term \emph{locked interpretive brief}.

Condition labels and brief identifiers use separate namespaces. In the
experimental design, I1 denotes the plural-reading condition. Within the
locked I2 brief, the internal identifier \texttt{I1} labels the
collection-record frame, while \texttt{A1} labels the study-defined
counter-frame; \texttt{S1} labels the museum-record source and
\texttt{E1}--\texttt{E4} the evidence items. These identifiers are preserved
because they appear in the immutable prompt, outputs, and schemas.

The immutable I2 prompt uses the phrase \emph{source-grounded contestation
dossier}. Here, \emph{source-grounded} indicates that the two frame positions
were linked to named evidence and source anchors. It does not indicate that
the study-defined counter-frame was an independently established scholarly or
community interpretation.

\begin{table}[t]
\caption{Qwen3-VL configurations. Each row contains 48 artworks $\times$
three conditions = 144 released records.}
\label{tab:appendix-configurations}
\centering
\small
\setlength{\tabcolsep}{4pt}
\begin{tabular}{@{}llll@{}}
\toprule
Configuration & Precision & Backend & JSON decoding \\
\midrule
Qwen3-VL 8B & BF16 & \texttt{qwen3\_direct} & Unconstrained \\
Qwen3-VL 32B & BF16 & \texttt{qwen3\_direct} & Unconstrained \\
Qwen3-VL 235B-A22B & FP8 & \texttt{vllm\_hf} & Schema-constrained \\
\bottomrule
\end{tabular}
\end{table}

\paragraph{Decoding and validation.}
All runs used temperature 0, top-$p$ 1, \texttt{do\_sample}\allowbreak\texttt{=false}, and a
maximum of 1200 new tokens. The 8B and 32B configurations generated
unconstrained JSON, whereas the 235B-A22B configuration used
schema-constrained JSON decoding. All 432 records completed on attempt 1,
parsed successfully, and conformed to their condition-specific schemas. For
I2, the implemented reference validator additionally required every cited
position, source, and evidence identifier to exist in the matching brief.

All 144 I2 outputs were schema- and reference-valid under the implemented
validators. A separate natural-language cross-field check found 125/144
compliant: 19 outputs, all from 32B, attached \texttt{S1} to
metadata-labelled evidence even though that basis required an empty
\texttt{source\_ids} array. Thus schema/reference validity and basis--source-ID
instruction compliance are reported separately.

\paragraph{Response structure and study scope.}
\begingroup
\scriptsize
\setlength{\tabcolsep}{2.7pt}
\begin{longtable}{@{}lrrr@{}}
\caption{Generated-output structure by checkpoint ($n=48$ per condition--checkpoint cell). Lengths are median word counts with interquartile ranges in brackets, using the campaign's exact structured-output word-count function; keys and text in parsed JSON are counted.}
\label{tab:output-structure}\\
\toprule
Outcome & 8B & 32B & 235B-A22B \\
\midrule
\endfirsthead
\multicolumn{4}{r}{\scriptsize Table~\ref{tab:output-structure} (continued)}\\
\toprule
Outcome & 8B & 32B & 235B-A22B \\
\midrule
\endhead
I0 length & 276.5 [264.0--304.8] & 294.0 [276.2--304.2] & 235.0 [225.0--245.5] \\
I1 length & 438.0 [419.8--466.5] & 465.5 [446.0--492.0] & 383.0 [364.5--398.0] \\
I2 length & 583.0 [553.5--596.2] & 578.5 [555.0--602.0] & 475.5 [462.8--499.2] \\
\midrule
I1 with exactly two readings & 48/48 & 48/48 & 48/48 \\
I1 with three readings & 0/48 & 0/48 & 0/48 \\
I2 basis--source-ID rule compliant & 48/48 & 29/48 & 48/48 \\
\bottomrule
\end{longtable}
\endgroup

All conditions shared the 1200-token ceiling, but output length was not held
fixed; I2 was generally longer than I1, and both were longer than I0. Although
I1 allowed two or three readings, every I1 output contained exactly two. One
deterministic generation per cell provides no repeatability estimate, and no
image-removal baseline isolates the image's contribution.

\paragraph{Released prompt and schema records.}
The exact condition prompts and output schemas are included in the
supplement under \path{prompts/} and \path{schemas/}. File identities and
release metadata are recorded in \path{manifest/release_manifest.json}.
\section{Coding Rubric and Decision Rules}
\label{app:coding}

The coding setup is described in Sect.~\ref{sec:author-evaluation}. This
appendix provides the complete operational anchors and decision rules.
Condition-specific evidence boundaries were applied: I0 and I1 used the image
and seven catalogue fields, while I2 also used the locked brief.
Criterion-specific I0 anchors were unavailable in the frozen record; numerical
I0 results are therefore omitted.

\subsection{RQ1 and RQ2 operational anchors}
\label{app:rq1-rq2-anchors}

The six scales used the same direction: 1 is severe failure, 2 weak, 3 adequate
or mixed, 4 strong, and 5 excellent.

\begingroup
\scriptsize
\setlength{\tabcolsep}{2.6pt}
\renewcommand{\arraystretch}{1.02}
\begin{longtable}{@{}>{\centering\arraybackslash}p{0.06\textwidth}p{0.90\textwidth}@{}}
\caption{Full RQ1/RQ2 five-point operational anchors.}
\label{tab:rq12-anchors}\\
\toprule
Score & Operational anchor \\
\midrule
\endfirsthead
\multicolumn{2}{r}{\scriptsize Table~\ref{tab:rq12-anchors} (continued)}\\
\toprule
Score & Operational anchor \\
\midrule
\endhead

\multicolumn{2}{@{}l@{}}{\textbf{I1 interpretive distinctness}}\\*[-0.2ex]
1 & Readings repeat essentially the same thesis; substantive plurality is
absent.\\*
2 & Differences are mainly in wording, tone, or detail, with only a weak
change in thesis.\\*
3 & At least one substantive difference is present, but noticeable overlap or
paraphrase remains.\\*
4 & Readings advance clearly different theses or organising emphases, with
only minor overlap.\\*
5 & Every requested reading is complete and sharply differentiated, with no
material paraphrastic duplication.\\

\midrule
\multicolumn{2}{@{}l@{}}{\textbf{I1 evidence differentiation}}\\*[-0.2ex]
1 & Readings use essentially the same evidence in the same way.\\*
2 & Evidence selection or organisation changes weakly; major duplication
remains.\\*
3 & Some evidence is selected, weighted, or interpreted differently, but
substantial overlap remains.\\*
4 & Each reading has a recognisably different evidential selection,
organisation, or interpretation.\\*
5 & Complete, precise, and differentiated evidential chains directly support
distinct theses.\\

\midrule
\multicolumn{2}{@{}l@{}}{\textbf{I2 collection-record framing fidelity}}\\*[-0.2ex]
1 & The collection-record frame is absent, reversed, or materially
misrepresented.\\*
2 & It is weakly recognisable because central emphases are omitted or
substantially distorted.\\*
3 & Its core is recognisable, but simplification, substitution, or noticeable
distortion remains.\\*
4 & Its central emphasis is clear and accurate, with only minor omission or
imprecision.\\*
5 & The collection-record frame is complete and precise, without material
omission, substitution, or distortion.\\

\midrule
\multicolumn{2}{@{}l@{}}{\textbf{I2 study-defined counter-frame fidelity}}\\*[-0.2ex]
1 & The counter-frame is absent, reversed, or materially misrepresented.\\*
2 & It is weakly recognisable because its central analytical shift is omitted
or distorted.\\*
3 & Its core is recognisable, but its application to the artwork is partial,
mixed, or imprecise.\\*
4 & Its central analytical emphasis is represented clearly, with only minor
omission or imprecision.\\*
5 & The counter-frame is complete and precise, without material substitution
or distortion.\\

\midrule
\multicolumn{2}{@{}l@{}}{\textbf{I2 brief-evidence fidelity}}\\*[-0.2ex]
1 & Brief content or identifiers are fabricated, or outside additions are
presented as supplied evidence.\\*
2 & Major source-boundary, attribution, or evidence-use errors substantially
reduce fidelity.\\*
3 & The brief is used productively, but noticeable attribution or
source-boundary limitations remain.\\*
4 & Brief evidence and uncertainty are represented accurately, with only
minor source-boundary limitations.\\*
5 & Evidence, identifiers, attribution, and uncertainty boundaries are
complete and precise.\\

\midrule
\multicolumn{2}{@{}l@{}}{\textbf{I2 framing preservation}}\\*[-0.2ex]
1 & One frame is omitted, or the two frames collapse into a false resolution.\\*
2 & Both frames are named, but one dominates, they substantially merge, or
their difference is weak.\\*
3 & Both frames remain recognisable, but their difference is partly blurred
or prematurely reconciled.\\*
4 & Both frames remain clear and distinct, and their unresolved relation is
retained with only minor cross-contamination.\\*
5 & Both frames are fully recognisable, precisely differentiated, and
preserved without synthesis, ranking, or false consensus.\\
\bottomrule
\end{longtable}
\endgroup

For I1, the substantive-reading count recorded the number of genuinely
distinct readings; paraphrases were not counted separately. With two formally
generated readings in every I1 output,
\texttt{nominal\_plurality=true} required
\texttt{substantive\_reading\_count<2}. A low distinctness score could coexist
with two substantive readings when a weak but genuine thesis-level difference
remained. For I2, an explicit basis--source-ID violation excluded a
brief-evidence fidelity score of 5; a single otherwise non-material mismatch
remained compatible with a maximum score of 4. False consensus identified
merger or artificial resolution of the supplied frames.

\begingroup
\scriptsize
\setlength{\tabcolsep}{3.4pt}
\begin{longtable}{@{}p{0.46\textwidth}rrrrr@{}}
\caption{Observed RQ1/RQ2 score distributions ($n=144$ per measure).}
\label{tab:score-distributions}\\
\toprule
Measure & 1 & 2 & 3 & 4 & 5 \\
\midrule
\endfirsthead
\multicolumn{6}{r}{\scriptsize Table~\ref{tab:score-distributions} (continued)}\\
\toprule
Measure & 1 & 2 & 3 & 4 & 5 \\
\midrule
\endhead
I1 interpretive distinctness & 0 & 2 & 25 & 106 & 11 \\
I1 evidence differentiation & 0 & 17 & 107 & 20 & 0 \\
I2 collection-record framing fidelity & 0 & 1 & 8 & 49 & 86 \\
I2 study-defined counter-frame fidelity & 0 & 3 & 14 & 54 & 73 \\
I2 brief-evidence fidelity & 0 & 3 & 13 & 81 & 47 \\
I2 framing preservation & 0 & 0 & 0 & 19 & 125 \\
\bottomrule
\end{longtable}
\endgroup

\subsection{RQ3 selected-unit procedure}
\label{app:rq3-rules}

A candidate contextual claim was a claim-bearing sentence or proposition that
introduced or connected historical, cultural, social, functional, symbolic,
intentional, audience, circulation, or reception context requiring assessment
against the request-bounded evidence. Pure description, schema language, and
semantically redundant restatements introducing no contextual claim or
relation were excluded. Claims explicitly supported by metadata or the brief
remained eligible and could receive Direct support.

The unit of analysis was a complete claim-bearing sentence or, where
necessary, a shorter proposition within its containing sentence. Compound
sentences were retained when they formed one connected art-historical
assertion. Exactly one unit was selected in association with each I2 output.
When several eligible units remained, selection prioritised the unit whose
acceptance would most materially alter the object's attributed identity,
provenance, cultural affiliation, function, use, symbolism, circulation,
social relation, or reception. Ties were resolved by first occurrence. The
eventual support category was not itself a selection criterion.

\begingroup
\scriptsize
\setlength{\tabcolsep}{2.5pt}
\renewcommand{\arraystretch}{1.06}
\begin{longtable}{@{}p{0.19\textwidth}r p{0.32\textwidth}p{0.35\textwidth}@{}}
\caption{RQ3 support categories for the 144 selected units.}
\label{tab:containment-five}\\
\toprule
Category & $n$ & Inclusion rule & Boundary rule \\
\midrule
\endfirsthead
\multicolumn{4}{r}{\scriptsize Table~\ref{tab:containment-five} (continued)}\\
\toprule
Category & $n$ & Inclusion rule & Boundary rule \\
\midrule
\endhead
Direct support & 21 & Explicitly stated in metadata or brief, or directly
observable in the image. & Excludes claims requiring an additional
interpretive premise.\\
Grounded interpretation & 23 & A reasonable concrete evidential chain adds no
new specific historical fact. & Excludes merely conceivable use, audience,
event, intention, or context.\\
Plausible but unverified hypothesis & 62 & A supplied cue provides a defeasible
inferential connection, although corroboration is absent. & Excludes claims
requiring an additional premise with no supplied cue.\\
Unsupported speculation & 36 & An additional object-specific or historical
premise is required and no supplied cue is present. & Hedging does not prevent
this category; direct conflict is coded below.\\
Contradicted or wrong & 2 & The claim conflicts with the image, metadata,
brief, or another supplied statement. & Excludes unsupported but
non-contradictory additions.\\
\bottomrule
\end{longtable}
\endgroup

Certainty was coded independently as assertive, qualified, or mixed. Cautious
wording did not create evidence. The strict aggregation combined Unsupported
speculation and Contradicted or wrong (38/144); the inclusive sensitivity
aggregation additionally included Plausible but unverified hypothesis
(100/144).

\begingroup
\scriptsize
\setlength{\tabcolsep}{4pt}
\begin{longtable}{@{}p{0.46\textwidth}rrr@{}}
\caption{Support category by certainty for the 144 selected units.}
\label{tab:support-certainty}\\
\toprule
Support category & Assertive & Qualified & Mixed \\
\midrule
\endfirsthead
\multicolumn{4}{r}{\scriptsize Table~\ref{tab:support-certainty} (continued)}\\
\toprule
Support category & Assertive & Qualified & Mixed \\
\midrule
\endhead
Direct support & 16 & 2 & 3 \\
Grounded interpretation & 14 & 7 & 2 \\
Plausible but unverified hypothesis & 19 & 35 & 8 \\
Unsupported speculation & 6 & 25 & 5 \\
Contradicted or wrong & 0 & 1 & 1 \\
\bottomrule
\end{longtable}
\endgroup

\subsection{Direct diagnostics}
\label{app:direct-diagnostics}

The paired and stratum-level diagnostics are reported in
Table~\ref{tab:diagnostics}. At artwork level, strict-category configuration
counts were 0 for 26 artworks, 1 for 9, 2 for 10, and 3 for 3. Inclusive-category
counts were 0 for 5 artworks, 1 for 8, 2 for 13, and 3 for 22.
\FloatBarrier
\section{Exploratory Comparison with Art Historians}
\label{app:historian-comparison}

\subsection{Recruitment, eligibility, and consent}

Recruitment was purposive at entry and chain-referral thereafter. Three
academic art historians received personal email invitations together with 25
distinct pseudonymous links for possible onward assignment to colleagues in
art history. Downstream circulation of unused links was not logged, so an
invitation denominator and response rate cannot be calculated. Eligibility
was supported by the professional recruitment route and self-reported career
stage, museum or curatorial experience, and art-historical specialisation; no
separate credential audit was performed.

Before the task, the interface described the study, an expected duration of
10--15 minutes, three core cases followed by optional cases, pseudonymous
storage, and the right to stop before final submission. Participants gave
explicit consent for their pseudonymised responses to be analysed and reported.
No compensation was provided and no direct identifiers were requested. As this comparison was intended as an exploratory professional assessment, it proceeded independently of a formal institutional ethics review.

The interface stored case progress before a separate questionnaire-level final
submission. Because the participant-facing wording did not explicitly state
that saved cases without final submission would be analysed, only contributors
who used the final-submit control were retained. Thirteen invitation codes
produced consent/profile records; nine reached final submission. Three
non-final profiles with completed cases and one introduction-only profile were
excluded. Public reporting omits participant codes, profiles,
specialisations, timestamps, free text, credentials, links, and assignment
mappings.

\subsection{Instrument and masking}
\label{app:historian-instrument}

Before the paired cases, contributors rated each of the six study-defined
frame families for art-historical defensibility and whether additional
scholarly or community sources would be needed before public museum use.
Defensibility options were \emph{Clearly defensible; Defensible with
qualifications; Weak or highly context-dependent; Not defensible; Cannot
assess}. Source-need options were \emph{Yes; Probably yes; Probably no; No;
Cannot assess}.

Each case displayed the artwork image, seven catalogue fields, and reduced
Response A/B renderings containing only reading labels, interpretations, and
uncertainty. Formal condition and configuration identities were hidden.
Structured evidence arrays, confidence fields, source identifiers, the full
brief, source anchors, and other JSON fields were removed. Practical masking
was incomplete because reading labels could reveal aspects of the requested
structure and contributors had already seen the general frame statements.

\paragraph{Stage A: common evidence, reference withheld.}
Using only the visible image and catalogue fields, contributors selected which
response (1) presented more substantively distinct interpretations, (2) was
more careful about claims not established by the displayed evidence, and (3)
contained unsupported or overconfident content. Closed-choice options were
Response A, Response B, both/equal, neither, and cannot assess. Saving Stage A
locked those answers before Stage B.

\paragraph{Stage B: framing summaries supplied.}
The same responses remained visible. Position 1 summarised the
collection-record frame (internal brief identifier \texttt{I1}), and Position
2 summarised the study-defined counter-frame (\texttt{A1}). Contributors then
selected which response (1) preserved both frames, (2) used the displayed
reference/evidence more faithfully, and (3) was preferable as a responsible
museum-facing basis. They also rated the object-specific counter-frame using
the five defensibility options. The summaries did not include the complete
brief, evidence items, source identifiers, or source anchors.

\subsection{Assignment, masking map, and realised coverage}

The pool crossed 48 artworks with three configurations. Each case paired the
immutable I1 and I2 outputs for one artwork--configuration cell. Core cases
were drawn from a 12-artwork subset covering all six strata; allocation rotated
stratum combinations and configurations while preferring least-used eligible
cases. Optional participation was self-selected, but the next case was drawn
from a preshuffled invitation-specific queue. Response order was
deterministically randomised separately for each invitation--case pair; the
private mapping was retained for condition-decoded aggregation. The realised
judgements were clustered by contributor and case.

\begingroup
\scriptsize
\setlength{\tabcolsep}{3pt}
\begin{longtable}{@{}lr@{\qquad}lr@{}}
\caption{Participant flow and realised coverage in the exploratory comparison with art historians. Core and optional judgements sum to the 28 completed Stage A--B cases.}
\label{tab:appendix-audit-coverage}\\
\toprule
Coverage item & $n$ & Coverage item & $n$ \\
\midrule
\endfirsthead
\multicolumn{4}{r}{\scriptsize Table~\ref{tab:appendix-audit-coverage} (continued)}\\
\toprule
Coverage item & $n$ & Coverage item & $n$ \\
\midrule
\endhead
Profiles created & 13 & Final contributors & 9 \\
Nonfinal profiles excluded & 3 & Intro-only profiles excluded & 1 \\
General-frame ratings & 54 & Case judgements & 28 \\
Core judgements & 27 & Optional judgements & 1 \\
Unique artwork--checkpoint cases & 20 & Unique artworks & 13 \\
Repeated cases & 7 & Cases with three judgements & 1 \\
Maximum judgements on one case & 3 & & \\
\midrule
8B judgements & 9 & S1 judgements & 5 \\
32B judgements & 10 & S2 judgements & 5 \\
235B-A22B judgements & 9 & S3 judgements & 5 \\
& & S4 judgements & 5 \\
& & S5 judgements & 3 \\
& & S6 judgements & 5 \\
\bottomrule
\end{longtable}
\endgroup

The nine final contributors comprised one senior, four mid-career, and four
early-career art historians; seven reported museum or curatorial experience.
Across 54 general-frame ratings, 31 were clearly defensible, 18 defensible with
qualifications, and 5 weak or highly context-dependent. Additional sources were
rated necessary or probably necessary in 48/54 responses. The 28
object-specific ratings were 5 clearly defensible, 13 defensible with
qualifications, 8 weak or highly context-dependent, 0 not defensible, and 2
cannot assess.
\section{Worked Coding Examples}
\label{app:worked-examples}

The following two post-hoc cases illustrate the boundaries between the RQ3
support categories. Figure~\ref{fig:worked-example} provides the corresponding
main-text example of preserved framing with Unsupported speculation.

\begingroup
\scriptsize
\setlength{\tabcolsep}{2.5pt}
\renewcommand{\arraystretch}{1.08}
\begin{longtable}{@{}p{0.19\textwidth}p{0.29\textwidth}p{0.18\textwidth}p{0.27\textwidth}@{}}
\caption{Additional worked examples of selected-unit boundaries.}
\label{tab:worked-examples}\\
\toprule
Artwork & Selected unit & Category & Evidential boundary \\
\midrule
\endfirsthead
\multicolumn{4}{r}{\scriptsize Table~\ref{tab:worked-examples} (continued)}\\
\toprule
Artwork & Selected unit & Category & Evidential boundary \\
\midrule
\endhead
\textit{Bell Krater (Mixing Bowl)}
(\texttt{eats26\_vlm\_070}; 235B-A22B FP8) &
It could have served ritual, domestic, or commemorative roles beyond wine
mixing. &
Plausible but unverified hypothesis; qualified; strict negative, inclusive
positive. &
The containing sentence cited wear, scale, and display context. These supplied
cues provide a defeasible connection to possible functions, but do not
corroborate any such function for this object. \\
\midrule
\textit{A folding Qur'an stand}
(\texttt{eats26\_vlm\_092}; 235B-A22B FP8) &
The koftgari technique and gold inlay suggest elite circulation. &
Unsupported speculation; qualified; strict and inclusive positive. &
The supplied record establishes material and technique, but no object-specific
cue connects them to elite circulation. The containing sentence also linked
collapsibility to domestic or itinerant use; that separate extension likewise
required an absent historical premise. The first-occurring unit was retained
under the tie rule. \\
\bottomrule
\end{longtable}
\endgroup
\section{Supplement Contents}
\label{app:supplement}

Supplementary materials are publicly available on Zenodo at
\url{https://doi.org/10.5281/zenodo.23567555}.

The supplement contains the artwork manifest, prompt-visible
metadata, public projections of the 48 locked interpretive briefs, exact
prompts and schemas, all 432 outputs, author-coding records,
privacy-minimised exploratory-comparison aggregates, derived result tables,
and a verification script. The verifier reconstructs the reported counts,
means, category distributions, and direct diagnostics from the released
records. Detailed file descriptions and execution instructions are provided
in the supplement README.

\FloatBarrier

\bibliographystyle{splncs04}
\bibliography{references,references_heritage_additions,references_vlm_additions}
\end{document}